\pdfoutput=1
\documentclass[letterpaper]{article}
\def\withsupplement{1}
\usepackage{iclr2027_conference,times}
\usepackage[hyphens]{url}
\usepackage{graphicx}
\usepackage{booktabs,array,tabularx}
\usepackage{amsmath,amssymb}
\usepackage{placeins}
\usepackage{wrapfig,needspace}
\usepackage{hyperref}
\hypersetup{hidelinks,
  pdftitle={CityLoop: Sandbox for Tool-Grounded Urban Navigation},
  pdfauthor={Gang Yang, Zhiqi Ge, Ziyang Pan, Juncheng Li, Qizhou Wang, Siliang Tang}}
\iclrfinalcopy
\newcommand{\cityloop}{CityLoop}
\newcommand{\routeground}{RouteGround}
\newcommand{\yes}{\checkmark}
\newcommand{\tabletext}{\small}
\usepackage{xcolor}
\newcommand{\suppref}[2]{\ifdefined\withsupplement\ref{#1}\else #2\fi}

\title{CityLoop: Sandbox for Tool-Grounded Urban Navigation}
\newcommand{\authorsep}{\hspace{0.65em}}
\author{%
Gang Yang$^{1,*}$\authorsep Zhiqi Ge$^{2,*}$\authorsep Ziyang Pan$^{3}$\authorsep
Juncheng Li$^{2}$\authorsep Qizhou Wang$^{2}$\authorsep Siliang Tang$^{2,\dagger}$\\
$^{1}$National University of Singapore\quad
$^{2}$Zhejiang University\quad
$^{3}$Zhipu AI%
}

\begin{document}

\maketitle
\lhead{}
\renewcommand{\headrulewidth}{0pt}
{\renewcommand{\thefootnote}{}%
\footnotetext{$^{*}$Equal contribution.\quad $^{\dagger}$Corresponding author.}}
\suppressfloats[t]

\begin{abstract}
Urban navigation requires an embodied agent to connect a user request with
global navigation guidance, local visual perception, continuous action, and
eventual arrival.  Existing research, however, typically studies these
components in isolation, making it difficult to evaluate how they work together
over complete routes.  We introduce \cityloop, a unified request-to-arrival
sandbox for tool-grounded urban navigation.  \cityloop\ connects online
navigation, 2D Gaussian Splatting (2DGS) simulation, and physical robots
through a shared policy interface, while providing controllable localization
perturbations and geographically aligned supervision from map and street-view
data.  Systematic evaluation in \cityloop\ reveals three limitations of existing
models: unreliable execution of navigation instructions even under clean
conditions, weak coordination between navigation guidance and egocentric
visual evidence, especially when the two disagree, and compounding errors over
long-horizon closed-loop execution.  To address these limitations, we introduce
\routeground, a capability-structured training framework that develops
navigation-context understanding, visual grounding, conflict-aware decision
making through counterfactual tool--vision conflicts, and full-route execution.
\routeground\ improves keypoint decision accuracy over the strongest baseline
from $47.6\%$ to $78.4\%$ with accurate localization and from $26.0\%$ to
$59.0\%$ under medium localization errors, achieves $46.0\%$ and $32.0\%$
success in complete 2DGS rollouts under clean and medium-error guidance,
respectively, and succeeds in 6 of 20 preliminary physical trials after
zero-shot transfer.
The project is available on: \url{https://github.com/lalayang123456-ctrl/cityloop.git}.
\end{abstract}

\begin{figure}[t]
  \centering
  \includegraphics[width=\textwidth]{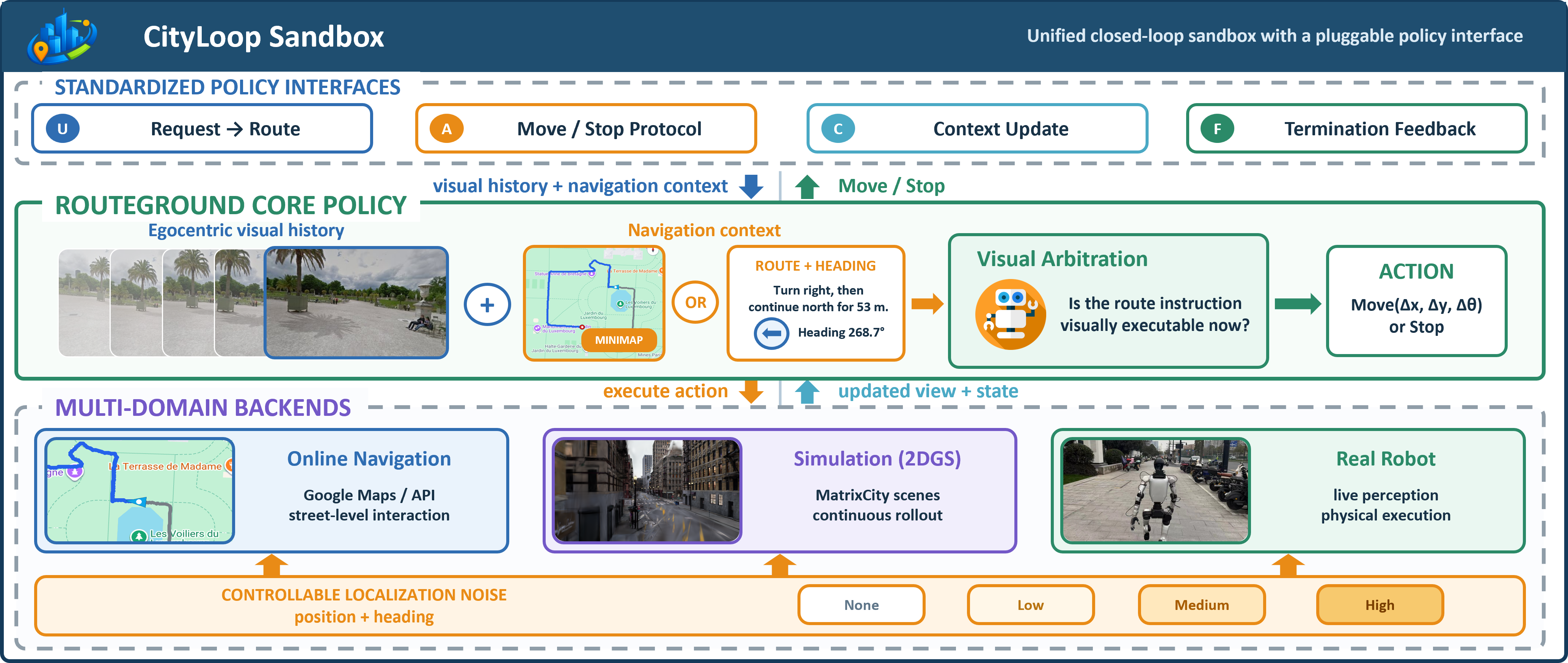}
  \caption{\cityloop\ sandbox and \routeground\ interaction.
  \cityloop\ unifies request-to-route initialization, move/stop execution,
  context updates, and termination feedback, and executes \routeground's
  actions online, in 2DGS simulation, or on a real robot, with optional pose
  perturbation.}
  \label{fig:cityloop}
\end{figure}

\section{Introduction}

Embodied agents operating in real cities must navigate over spatial scales far
beyond their instantaneous perceptual field.  A first-person camera provides
local road geometry and obstacle information, but cannot directly reveal
distant destinations or the full structure of a city-scale route.  In
practice, long-range navigation therefore benefits from combining local visual
perception with external navigation services that provide destination and
route information.  Yet successful urban navigation involves considerably more
than either route planning or local control alone: an agent must interpret a
user request, identify an appropriate destination, obtain and follow a route,
continuously relate navigation guidance to its current observations, and
determine when it has arrived.  This makes urban navigation a naturally
request-to-arrival, closed-loop system problem.

Prior work has made substantial progress on individual parts of this problem.
Street View environments support goal reaching and
language-guided navigation over city-scale panorama graphs
\citep{mirowski2018streetlearn,schumann2024velma}; web-scale videos and human
trajectories teach local urban behavior
\citep{liu2025citywalker,mei2026urbannav}; geographic hints and public routes
condition long-range and micromobility control
\citep{shah2022viking,li2025urbanvla}; task-specific methods target the last
meters of a route or long-horizon social assistance
\citep{zhao2026bridgenav,zhang2026walkwithme}; vision-language-action models
bring navigation policies to physical robots \citep{cheng2025navila}; and
simulators and benchmarks scale urban environments or evaluate navigation
behavior \citep{liu2026urbanverse,windecker2025navitrace}.  Together, these
efforts have established key building blocks for urban navigation, including
realistic environments, scalable data sources, capable policies, and physical
platforms.  Yet they are developed under different task formulations,
interfaces, and evaluation protocols, and the few systems that span the full
loop are task-specific pipelines validated through limited trials
\citep{zhang2026walkwithme,wang2025openbench}.  As a result, it remains
difficult to systematically study how request resolution, global navigation
guidance, local perception, sequential decision making, and physical execution
interact within a single complete navigation loop.

To enable such study, we introduce \cityloop, a unified sandbox for
request-to-arrival urban navigation (Figure~\ref{fig:cityloop}).  It resolves explicit or intent-based requests
into destinations and routes, then runs a policy through one interface on
online navigation platforms, 2DGS simulation, or a physical robot, refreshing
the navigation context after every action until the agent stops.  Because
routes, street-level panoramas, and destinations share one geographic frame,
\cityloop\ also converts navigation states into verifiable supervision drawn
from map and street-view data rather than videos, and benchmarks each stage
from POI resolution to closed-loop and physical execution.  Finally, it can
perturb the reported position and heading while leaving the physical state
unchanged, enabling matched evaluation under localization errors.

\begin{figure}[t]
  \centering
  \includegraphics[width=\linewidth]{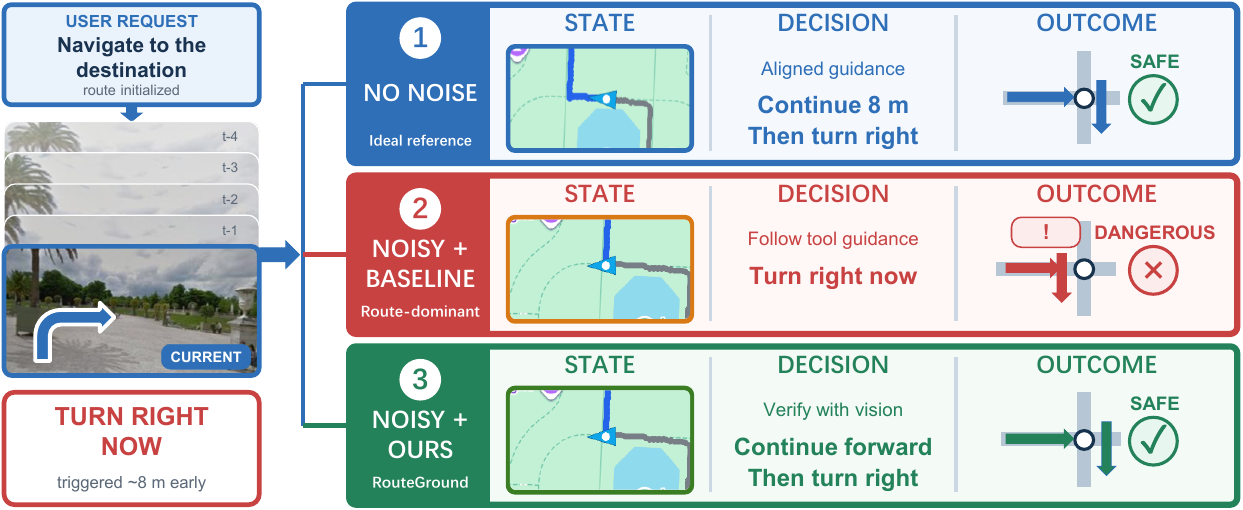}
  \caption{Turn execution under GPS offset. With accurate GPS, the
  agent reaches the turning point before turning.  When GPS offset triggers the
  cue early, a route-dominant baseline turns prematurely, whereas \routeground\
  uses egocentric history to continue safely to the correct turn.}
  \label{fig:motivation}
\end{figure}

Evaluating existing multimodal and navigation-specialized models within this
unified setting reveals three recurring limitations.  First, reliably following
navigation instructions remains difficult even with accurate localization:
models often fail to turn navigation context into the correct action at
decision-critical states.  Second, they struggle to use navigation guidance
and egocentric evidence jointly, especially when localization errors make the
two disagree; in Figure~\ref{fig:motivation}, a globally valid turn cue arrives
before the turning point.  Third, errors that look local compound over complete
routes by changing subsequent observations.  Successful urban navigation thus
requires understanding global guidance, grounding it in the current scene,
arbitrating between inconsistent sources, and composing reliable decisions
over time.

Motivated by these findings, we introduce \routeground, a capability-structured
training framework for tool-grounded urban navigation.  It first learns to
interpret navigation context and route structure, then grounds decisions at
visually critical states such as intersections and arrivals.  Its
\emph{Counterfactual Conflict Training} perturbs the pose behind the navigation
context while keeping the oracle action tied to the true physical state, so the
policy must judge whether the suggested maneuver is executable instead of
copying the tool.  Finally, complete closed-loop trajectories improve
closed-loop execution performance over long routes, including recovery from
earlier decisions.

To determine whether \routeground\ improves not only isolated decisions but
also end-to-end navigation, we evaluate it from decision-critical states to 2D
Gaussian Splatting (2DGS) \citep{huang2024twodgs} closed-loop rollouts and
physical robot deployment.  With accurate localization, \routeground\ raises
keypoint Decision Accuracy from $47.6\%$ for the strongest baseline to
$78.4\%$; under medium localization errors, it reaches $59.0\%$, whereas no
baseline exceeds $26.0\%$.  In complete 2DGS rollouts, where the best baseline
completes at most $4.0\%$ of routes, \routeground\ achieves Success Accuracy of
$46.0\%$ and $32.0\%$ under clean and medium-error guidance, and it transfers
zero-shot to a physical robot, succeeding in 6 of 20 preliminary trials.
Together, these results suggest that a unified request-to-arrival framework
exposes limitations that isolated subtasks hide, while capability-structured
training substantially improves complete urban navigation.

Our contributions are twofold:
\begin{itemize}
  \renewcommand{\labelitemi}{--}
  \item \textbf{\cityloop:} a unified request-to-arrival platform that connects
  online navigation, 2DGS simulation, and physical robots through one policy
  interface, converts map and street-view data into verifiable supervision,
  and benchmarks each stage from POI resolution to closed-loop and physical
  execution, including under controlled localization errors.
  \item \textbf{\routeground:} a capability-structured training framework that
  develops navigation-context understanding, visual grounding, conflict-aware
  decision making through counterfactual conflicts, and long-horizon
  closed-loop execution, improving keypoint decisions, closed-loop success, and
  zero-shot robot deployment.
\end{itemize}

\section{Related Work}

Table~\ref{tab:paradigm} situates \cityloop\ and \routeground\ among
representative urban-navigation policies, benchmarks, and environments.  We
review the two closest lines of work: urban policy learning and closed-loop
navigation environments.

\noindent\textbf{Urban Visual Navigation and Route-Conditioned Control.}
StreetLearn introduced city-scale goal-conditioned interaction over Street View
\citep{mirowski2018streetlearn}, while Touchdown, Retouchdown, and VELMA grounded
route language in urban panoramas
\citep{chen2019touchdown,mehta2020retouchdown,schumann2024velma}.  Recent
policies scale supervision from web video and human trajectories
\citep{liu2025citywalker,mei2026urbannav}, condition control on public routes
\citep{li2025urbanvla}, or study prior-free instruction following over the last
meters of a route \citep{zhao2026bridgenav}.  SocialNav and ABot-N0 broaden this
line toward socially aware and multi-goal navigation
\citep{chen2026socialnav,chu2026abotn0}, while S2E adds interactive reinforcement
learning after video pretraining \citep{he2026s2e}.  NaviTrace instead evaluates
image-space navigation traces without closed-loop execution
\citep{windecker2025navitrace}, while NavTrust benchmarks robustness to
perturbations in visual observations and instructions \citep{jiang2026navtrust}.
These works expand supervision, task scope, physical deployment, and robustness
evaluation, but do not make localization-induced disagreement between
public-route guidance and egocentric evidence a controlled object of both
evaluation and learning.

\begin{table}[!t]
\caption{Representative urban-navigation paradigms. POI search: resolving a
place or intent request into a destination. GPS/map robustness: trained or
evaluated under localization or route errors. Long-route E2E: complete
long-horizon execution. Navigation map: a map given to the policy.}
\label{tab:paradigm}
\centering
\small
\setlength{\tabcolsep}{2.0pt}
\renewcommand{\arraystretch}{0.9}
\begin{tabular*}{\textwidth}{@{\extracolsep{\fill}}>{\raggedright\arraybackslash}p{0.33\linewidth}ccccc@{}}
\toprule
\textbf{Work}
& \shortstack{\textbf{POI}\\\textbf{search}}
& \shortstack{\textbf{GPS/map}\\\textbf{robustness}}
& \shortstack{\textbf{Long-route}\\\textbf{E2E}}
& \shortstack{\textbf{Navigation}\\\textbf{map}}
& \shortstack{\textbf{Language}\\\textbf{instruction}} \\
\midrule
StreetLearn \citep{mirowski2018streetlearn}
& -- & -- & \yes & -- & -- \\
ViKiNG \citep{shah2022viking}
& -- & \yes & \yes & \yes & -- \\
VELMA \citep{schumann2024velma}
& -- & -- & \yes & -- & \yes \\
CityWalker \citep{liu2025citywalker}
& -- & -- & -- & -- & -- \\
UrbanNav \citep{mei2026urbannav}
& -- & -- & -- & -- & \yes \\
UrbanVLA \citep{li2025urbanvla}
& -- & \yes & \yes & -- & \yes \\
Walk With Me \citep{zhang2026walkwithme}
& \yes & -- & \yes & -- & \yes \\
BridgeNav \citep{zhao2026bridgenav}
& \yes & -- & -- & -- & \yes \\
S2E \citep{he2026s2e}
& -- & -- & -- & -- & -- \\
NaviTrace \citep{windecker2025navitrace}
& -- & -- & -- & -- & \yes \\
UrbanVerse \citep{liu2026urbanverse}
& -- & -- & \yes & -- & -- \\
\midrule
\textbf{\cityloop\ + \routeground}
& \textbf{\yes} & \textbf{\yes} & \textbf{\yes}
& \textbf{\yes} & \textbf{\yes} \\
\bottomrule
\end{tabular*}

\end{table}

\noindent\textbf{Closed-Loop Navigation Environments.}
Gibson and Habitat provide repeatable embodied evaluation in photorealistic
simulation \citep{xia2018gibson,savva2019habitat}; StreetLearn and Touchdown
support interaction over real city-scale panorama graphs
\citep{mirowski2018streetlearn,chen2019touchdown}.  MetaUrban and URBAN-SIM
provide scalable procedurally constructed urban simulation
\citep{wu2025metaurban,wu2025urbansim}, whereas Vid2Sim and UrbanVerse convert
videos into interactive training environments
\citep{xie2025vid2sim,liu2026urbanverse}.  These platforms improve scale,
realism, or sim-to-real transfer.  However, they do not provide a unified way
to study public route navigation across online navigation, simulation, and
physical deployment under localization errors.  To address this gap,
\cityloop\ connects the three domains through a shared interface and uses
controllable position and heading perturbations to create mismatches between
route guidance and visual observations.

\section{Task Formulation and the CityLoop Environment}

We first formalize tool-grounded urban navigation from request to arrival, and
then present \cityloop\ and the navigation system built upon it.
Figure~\ref{fig:cityloop} shows how a unified policy interface connects
\routeground's decisions to online navigation, 2DGS simulation, and real-world
deployment, with optional perturbation of the reported position and heading.

\subsection{Tool-Grounded Urban Navigation}
\label{sec:task-setting}

To make the above problem precise, we define tool-grounded urban navigation
from request initialization to final arrival.  Given a user request $q$ and an
initial pose $p_0$, the system resolves a destination $\hat g$ and obtains a
global route $r$ from a navigation tool.  Destination resolution is an
upstream initialization step: the closed-loop route-execution phase begins
only when $\hat g$ satisfies the request.  Let $\mathcal{G}(q)$ denote the set
of valid destinations for $q$, and let $d_T=d(p_T,\hat g)$; complete task
success is
\begin{equation}
\begin{aligned}
\mathrm{Success}_{\mathrm{task}} &=
\begin{cases}
0, & \hat g \notin \mathcal{G}(q),\\
S_{\mathrm{nav}},
& \hat g \in \mathcal{G}(q),
\end{cases}\\
S_{\mathrm{nav}} &=
\mathbb{1}[d_T\leq\tau_{\mathrm{arrive}}]\,
\mathbb{1}[a_T=\operatorname{Stop}],
\end{aligned}
\label{eq:task-success}
\end{equation}
Thus, a valid destination is a prerequisite for navigation, and the episode
succeeds only if the agent actively outputs $\operatorname{Stop}$ within the
arrival threshold $\tau_{\mathrm{arrive}}$, set to 5\,m in all experiments;
the policy interface used during route execution is defined next.

Once the destination and route are initialized, navigation is a partially
observable sequential decision process with a shared policy interface.  At
step $t$, the latent state $s_t$ and policy input $X_t$ are
\begin{align}
s_t &= (p_t,\hat g,r,\rho_t,e_t),\\
X_t &= \left(I,V_{t-K+1:t},C_t,\bar A_{t-K+1:t-1}\right),
\label{eq:policy-input}
\end{align}
where $p_t$ is the current pose, $\rho_t$ is route progress, and $e_t$ is the
backend state; these variables are not exposed directly to the policy.  In
$X_t$, $I$ is the task instruction, $V_{t-K+1:t}$ is a bounded egocentric
visual history, $C_t$ is the current navigation context, and
$\bar A_{t-K+1:t-1}$ records the corresponding executed-action history; the
window length is $K=5$ in all experiments.  The navigation
context has two supported forms:
\begin{equation}
C_t =
\begin{cases}
M_t, & \text{minimap mode},\\
(H_t,R_t), & \text{heading--route mode},
\end{cases}
\label{eq:context}
\end{equation}
where $M_t$ is a local minimap, $H_t$ is the current heading, and $R_t$
describes the remaining route.  \routeground\ outputs only a high-level move or
stop action,
\begin{equation}
a_t \in
\left\{
\operatorname{Move}
\left(x_t^{\mathrm{right}},y_t^{\mathrm{forward}},\Delta\theta_t\right),
\operatorname{Stop}
\right\}.
\label{eq:action}
\end{equation}
This interface specifies the information consumed and produced by the policy;
the next subsection defines how \cityloop\ preserves this interface across
deployment domains.

\subsection{CityLoop: A Unified Closed-Loop Environment}
\label{sec:cityloop-env}

To support deployment across heterogeneous urban backends, \cityloop\ applies
the same closed-loop navigation task to online navigation platforms, simulation
platforms, and real-world deployment.  Their shared interaction is
\begin{equation}
(s_{t+1},V_{t+1},C_{t+1},f_t)=\operatorname{Step}_{d}(s_t,\bar a_t),\quad
d\in\{\mathrm{Online},\mathrm{Simulation},\mathrm{Real}\}.
\label{eq:step}
\end{equation}
where $\bar a_t$ is the executed action and $f_t$ is task feedback.  All three
domains share destination and route semantics, visual history, the two
navigation-context modes, the move/stop protocol, and termination feedback, so
the policy interacts with each domain through the same decision interface.
Online navigation platforms provide maps, routes, and panoramic observations
aligned with real streets; simulation platforms provide controllable rendering
and state transitions; and the real-world interface receives live perception
and localization from a physical platform.  This policy-level contract leaves
backend dynamics domain-specific while requiring every domain to regenerate
the next navigation context from its latest position and heading.

Real-world localization is updated online and can be inaccurate.  Accordingly, after
every action, \cityloop\ refreshes the navigation context from the latest
backend state and can perturb its reported position and heading at four severity
levels, while leaving the physical trajectory and visual observations
unchanged.  This isolates the effect of localization errors across
backends and provides the environment on which the complete navigation system
is built.

\subsection{Request-to-Arrival Navigation System}
\label{sec:navigation-system}

With the \cityloop\ environment established, we build a request-to-arrival
navigation system to complete the task through its unified interaction
interface.  Given a user request, the system queries online navigation APIs to
filter candidate POIs, resolve the destination, and obtain the corresponding
global route and initial navigation context.  During route execution, it
combines the current and four preceding egocentric views with the latest
navigation context and executed-action history, and \routeground\ predicts a
move or stop action.  The selected action is issued through the \cityloop\
interface, which advances the active backend and returns the next egocentric
observation, updated navigation context, and task feedback.  Repeating this
loop connects API-based request handling with visually grounded
navigation until the agent stops at the destination.

\section{RouteGround: Capability-Structured Counterfactual Training}

\begin{figure}[!t]
  \centering
  \includegraphics[width=\textwidth]{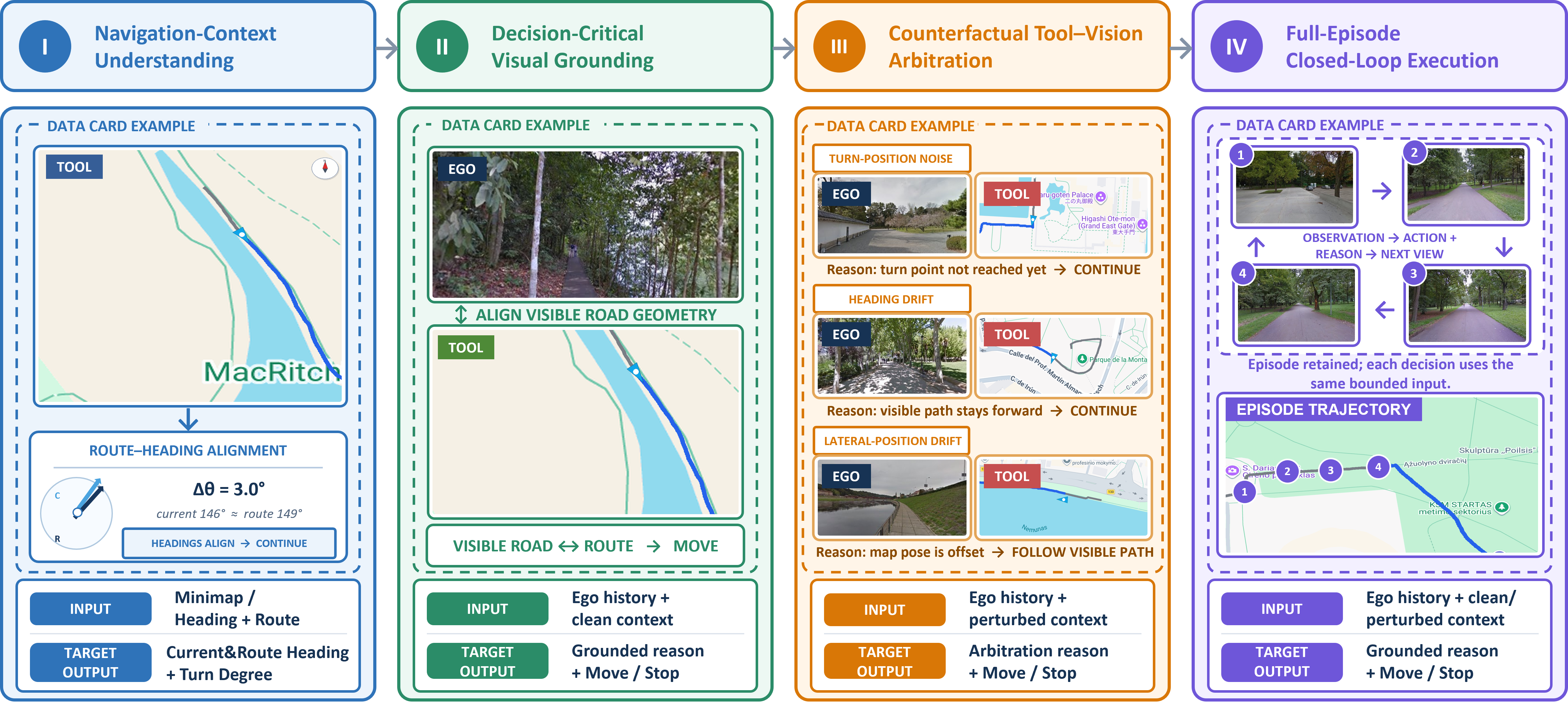}
  \caption{Training data and supervision targets for \routeground.
  Each column shows a representative data card together with its policy input
  and target output. The four groups supervise route-context understanding,
  visual grounding at critical states, arbitration under counterfactual
  tool--vision conflicts, and consistent decisions over complete closed-loop
  episodes.}
  \label{fig:training}
\end{figure}

\cityloop\ exposes verifiable closed-loop states, but the central learning
problem is to teach a policy when tool guidance is visually executable.  We
address this problem with \routeground, organizing its supervision into four
complementary capability groups.  Figure~\ref{fig:training} makes the training
signal explicit by pairing a representative data card in each group with its
policy input and target output.

\subsection{CityLoop-Grounded Data Construction}

\cityloop's value for learning extends beyond reproducing navigation: it turns
decision evidence that is difficult to annotate at scale in physical deployment
into explicit supervision.  At each closed-loop state, it aligns the bounded
egocentric history and navigation context with route-relative position,
progress, and an oracle move/stop action.  Because panoramic viewpoints, route
geometry, and destinations are registered in a shared latitude--longitude
coordinate system, the resulting supervision remains geographically aligned
with the corresponding real-world streets.  These aligned state--action pairs
provide reliable behavior labels, but an action alone does not specify the
evidence on which the decision should rely.

An oracle action tells the model what to do, but does not require it to connect
route guidance, egocentric observations, and visible road structure before
acting.  We therefore augment each fixed action with a short evidence-grounded
reason to encourage an explicit observation--comparison--decision process.  The
reason is generated through a constrained template from \cityloop\ ground truth
and the already fixed oracle action, keeping every decision fact verifiable and
action-consistent.  To diversify the reason's linguistic realization,
\texttt{gemini-3.1-flash-lite} \citep{googledeepmind2026gemini31flashlite} is
used for constrained rewriting.

\subsection{Capability-Structured Training Data}

A homogeneous sample distribution is unlikely to cover route semantics, visual
grounding, tool conflict, and long-horizon execution equally well, so we
organize the constructed samples into four complementary capability groups:
\begin{equation}
\mathcal{D}_{\mathrm{train}} =
\left\{
\mathcal{D}_{\mathrm{context}},
\mathcal{D}_{\mathrm{grounding}},
\mathcal{D}_{\mathrm{counterfactual}},
\mathcal{D}_{\mathrm{episode}}
\right\}.
\label{eq:data-groups}
\end{equation}
All four groups use the same structured policy interface and supervised
fine-tuning objective, but differ in the decision situations and capabilities
they emphasize; sample counts, replay ratios, and optimization settings are
reported in supplementary Tables \suppref{tab:supp-stage-data}{S3} and
\suppref{tab:supp-optimization}{S4}.  In particular, context and grounding
supervision establish route-semantic understanding and visual alignment,
providing a clean reference against which tool--vision conflicts can be
defined.

The first two groups respectively establish navigation-context understanding
and local grounding at decision-critical states.
$\mathcal{D}_{\mathrm{context}}$ teaches the model to interpret position,
heading, and route structure from a minimap, or current heading, remaining
route, and next-turn semantics in heading--route mode, and map either
representation to the shared action space.
$\mathcal{D}_{\mathrm{grounding}}$ focuses on turns, intersections, and arrival
states, where route semantics must be associated with visible road geometry.
Because the tool and oracle action usually agree in these clean samples,
however, a policy can still minimize its loss by over-relying on the tool
without learning the true correspondence between egocentric evidence and the
minimap's road topology.

Counterfactual supervision explicitly breaks this tool-copying shortcut by
exposing the model to samples in which navigation context conflicts with the
current visual evidence.  A counterfactual sample takes the form
$(V_t,\widetilde C_t,a_t^*)$, where position or heading perturbations alter the
visible navigation context, while the oracle action remains determined by the
underlying physical state and visible road geometry.  By making route guidance
inconsistent with the current street, these samples require the policy to judge
whether the suggested maneuver is executable instead of directly copying the
tool instruction.  This supervision converts unconditional route following
into visually conditioned tool arbitration, the central training mechanism of
\routeground, while representative full episodes extend the learned behavior
beyond isolated conflicts.

Decision-critical and counterfactual samples train local choices, but cannot
fully show how one action changes subsequent observations and accumulates into
drift, loops, or premature stopping.  $\mathcal{D}_{\mathrm{episode}}$ therefore
preserves representative complete closed-loop episodes spanning initialization,
continuous motion, intersections, tool conflicts, recovery, late-route states,
and active stopping.  Each episode remains a physically continuous data and
sampling unit, while every training input still follows the bounded interface
in Equation~\ref{eq:policy-input} and exposes only recent egocentric and executed
action history.  Together, the four groups cover route understanding, visual
grounding, conditional tool arbitration, and continuous closed-loop execution.

\section{Experiments}
\label{sec:experiments}

We evaluate whether \routeground\ improves decision-critical grounding under
clean and corrupted guidance, whether these gains persist through complete
2DGS routes, and whether the same policy transfers zero-shot to a physical
robot.  Controlled training variants further isolate the contributions of
context understanding, visual grounding, counterfactual arbitration, and
full-episode supervision.

\begin{table}[!t]
\caption{Main results. POI: accuracy on 500 place requests (N/A: navigation
policies without a tool-calling interface). Nav.: navigation context as a minimap image or, if
unsupported, route text. All methods share the five-frame egocentric history,
perturbations, and action budgets.}
\label{tab:main-results}
\centering
\tabletext
\setlength{\tabcolsep}{1.8pt}
\begin{tabular*}{\textwidth}{@{\extracolsep{\fill}}>{\raggedright\arraybackslash}p{0.34\linewidth}cccccccccc@{}}
\toprule
\textbf{Model}
& \textbf{Nav.}
& \textbf{POI}
& \multicolumn{4}{c}{\textbf{Keypoint Decision (\%)}}
& \multicolumn{4}{c}{\textbf{2DGS Closed-Loop (\%)}} \\
\cmidrule(lr){4-7}\cmidrule(lr){8-11}
& \textbf{input} & \textbf{Acc. (\%)} & \textbf{None} & \textbf{Low} & \textbf{Med.} & \textbf{High}
& \textbf{None} & \textbf{Low} & \textbf{Med.} & \textbf{High} \\
\midrule
\multicolumn{11}{l}{\textit{Proprietary Multimodal Models (API)}}\\
GPT-5.6-sol \citep{openai2026gpt56sol}
& Image & 94.8 & 47.6 & 36.3 & 15.4 & 18.3 & 2.0 & 0 & 0 & 0\\
Claude-Sonnet-5 \citep{anthropic2026claudesonnet5}
& Image & \textbf{95.9} & 16.5 & 19.4 & 10.3 & 17.2 & 0 & 0 & 0 & 0\\
Gemini-3.6-Flash \citep{google2026gemini36flash}
& Image & 93.3 & 24.9 & 19.0 & 10.6 & 15.0 & 0 & 0 & 0 & 0\\
\addlinespace[1pt]
\multicolumn{11}{l}{\textit{Open-Source Multimodal Models}}\\
Qwen3-VL-4B \citep{bai2025qwen3vl}
& Image & 91.6 & 15.4 & 17.2 & 12.8 & 15.4 & 0 & 0 & 0 & 0\\
Qwen3-VL-8B \citep{bai2025qwen3vl}
& Image & 92.1 & 23.1 & 25.6 & 23.4 & 23.8 & 4.0 & 0 & 0 & 0\\
\addlinespace[1pt]
\multicolumn{11}{l}{\textit{Released Navigation Models}}\\
NaVid \citep{zhang2024navid}
& Text & N/A & 25.3 & 26.7 & 24.9 & 26.4 & 0 & 0 & 0 & 0\\
NaVILA \citep{cheng2025navila}
& Text & N/A & 25.3 & 25.3 & 24.9 & 25.6 & 0 & 0 & 0 & 0\\
StreamVLN \citep{wei2026streamvln}
& Text & N/A & 25.3 & 23.4 & 24.2 & 26.0 & 0 & 0 & 0 & 0\\
OmniVLA-edge \citep{hirose2026omnivla}
& Text & N/A & 26.0 & 26.0 & 26.0 & 26.0 & 0 & 0 & 0 & 0\\
LeLaN \citep{hirose2024lelan}
& Text & N/A & 20.5 & 20.1 & 20.5 & 20.5 & 0 & 0 & 0 & 0\\
\addlinespace[1pt]
\multicolumn{11}{l}{\textit{Fine-Tuned Qwen3-VL-4B (Ours)}}\\
\textbf{\routeground}
& Image & 92.1 & \textbf{78.4} & \textbf{60.1} & \textbf{59.0} & \textbf{44.0}
& \textbf{46.0} & \textbf{26.0} & \textbf{32.0} & \textbf{18.0}\\
\bottomrule
\end{tabular*}

\end{table}

\subsection{Experimental Setup}
\label{sec:setup}

\paragraph{Deployment domains.}
\cityloop\ instantiates the same request-to-arrival policy interface across
Google-based online navigation, MatrixCity 2DGS simulation
\citep{li2023matrixcity,huang2024twodgs}, and physical deployment on a Unitree
G1.  These domains respectively support controlled keypoint evaluation,
complete-route rollouts, and zero-shot real-robot validation while sharing the
policy inputs, action semantics, context refresh, and stopping criterion
defined in Section~3.  Backend, rendering, and robot configurations are
provided in the supplementary material.

\paragraph{RouteGround fine-tuning.}
\routeground\ fine-tunes Qwen3-VL-4B-Instruct \citep{bai2025qwen3vl} with 4-bit
LoRA \citep{hu2022lora} by introducing the Stage~I--IV data sequentially, with
each stage
initialized from the preceding adapter.  All controlled variants share the
same backbone and policy contract; per-stage data sizes and schedules are
listed in supplementary Table \suppref{tab:supp-stage-data}{S3}, and
optimization and hardware settings in Table \suppref{tab:supp-optimization}{S4}.

\paragraph{Compared methods.}
We compare against the proprietary multimodal, open-source multimodal, and
released navigation models listed in Table~\ref{tab:main-results}
under different perturbation conditions.  All
methods receive the same five-frame egocentric history, and the navigation
context follows the minimap setting of \routeground; released navigation
policies that cannot take a map instead receive the same route as text, and
are adapted through their native interfaces to the shared action protocol.  All
methods use non-oracle inputs, matched perturbations, action budgets
matched in expected total translation (supplementary
Section~\ifdefined\withsupplement\ref{sec:supp-adaptation}\else C\fi), and identical
stopping criteria; navigation specialists are therefore reported
as adapted cross-domain references rather than fully matched baselines.
Model-specific prompts, checkpoints, and output mappings are given in the
supplementary material.

\begin{figure}[!t]
  \centering
  \includegraphics[width=\textwidth]{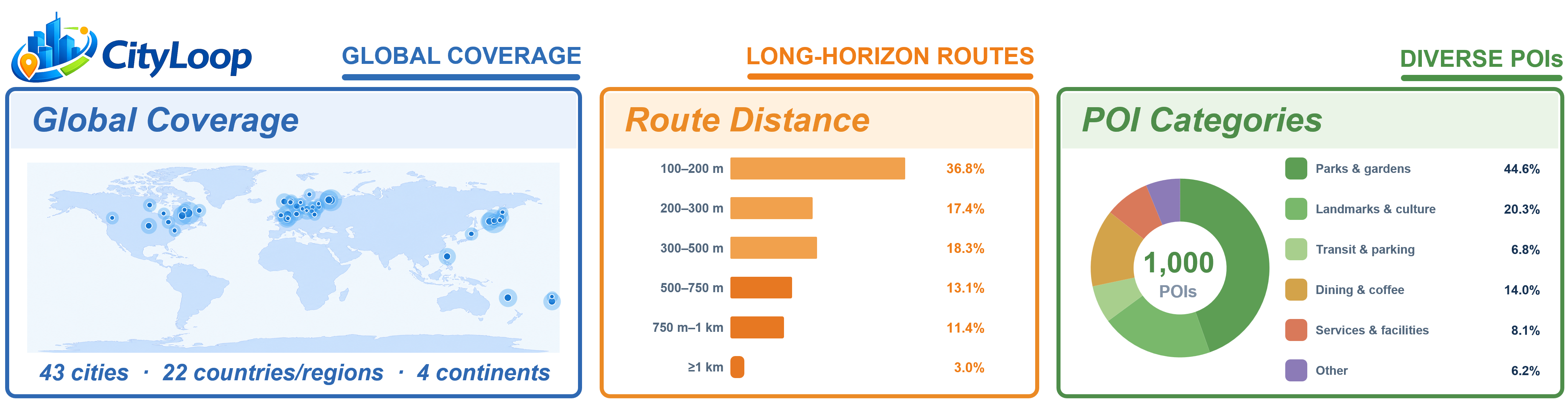}
  \caption{Diversity of the \cityloop\ benchmark: 43 cities in 22 countries or
  regions across four continents, with route-distance and POI-category
  distributions of the 1,000-route evaluation pool.}
  \label{fig:benchmark}
\end{figure}

\paragraph{CityLoop benchmark.}
The \cityloop\ source corpus spans 43 cities, 22 countries or regions, and four
continents; Figure~\ref{fig:benchmark} summarizes its geographic coverage and
the distance and destination diversity of the 1,000-route evaluation pool.
Destination resolution is not the main bottleneck for tool-using models, which
exceed $91\%$ on the 500-request set; we thus focus on closed-loop route
execution.
Open-loop evaluation applies four matched perturbation levels to 1,000 base
states, while closed-loop evaluation injects perturbations online over 50 2DGS
routes.
Training and evaluation are separated at the route level, and we report
keypoint Decision Accuracy and 2DGS closed-loop Success Accuracy.  Dataset
composition, perturbation ranges, and metric details are provided in the
supplementary material.

\subsection{Main Results}

\begin{wrapfigure}[16]{r}{0.47\textwidth}
  \vspace{-\intextsep}%
  \centering
  \includegraphics[width=\linewidth]{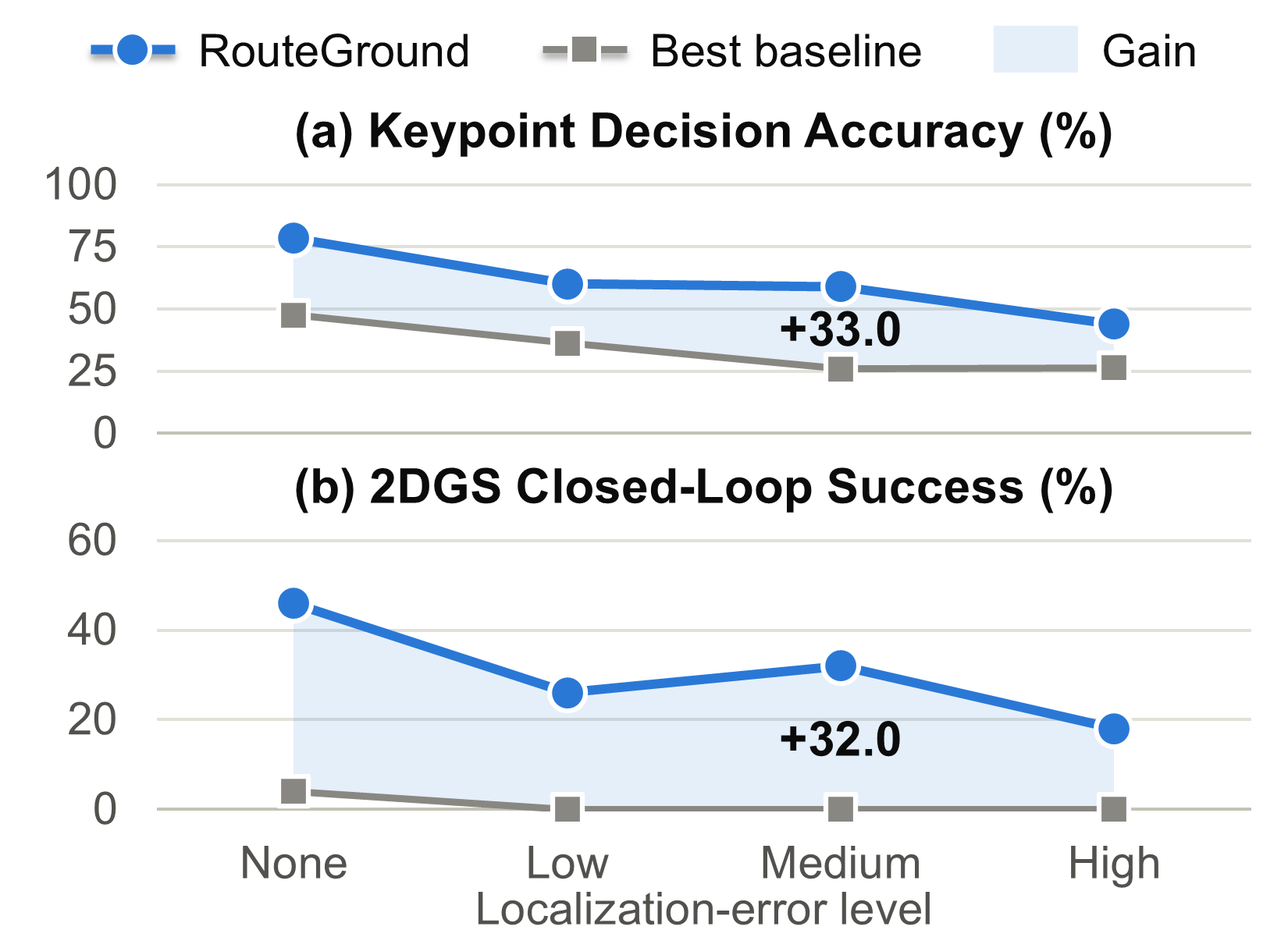}
  \caption{Robustness across localization-error levels. Each baseline
  point is the strongest non-RouteGround result at that level.}
  \label{fig:robustness}
\end{wrapfigure}
Table~\ref{tab:main-results} shows that route semantics remain difficult even
with accurate localization; most baselines almost always predict forward
(supplementary Table \suppref{tab:supp-direction}{S9}).  The best baseline accuracy is $47.6\%$ under
clean guidance and $26.0\%$ under medium localization errors, whereas \routeground\
achieves $78.4\%$ and $59.0\%$, respectively.  Its advantage over
larger and navigation-specialized models indicates that the gain comes from
learned route grounding and conflict arbitration rather than scale alone.

The same advantage persists when local decisions are composed into complete
routes.  The best baseline obtains $4.0\%$ clean 2DGS Success Accuracy and none
succeeds under medium errors, while \routeground\ reaches $46.0\%$ and $32.0\%$.
These 2DGS results use the simulator's route projection, a safety mechanism
that returns invalid moves to the route.  To separate the policy's own success
from this assistance, we also evaluate two settings without projection,
keeping invalid moves in place or removing the walkability constraint;
\routeground\ still outperforms all baselines in both, and every baseline
obtains $0\%$ (supplementary
Section~\ifdefined\withsupplement\ref{sec:supp-projection}\else F.1\fi).
Thus, checking guidance against the visible scene keeps local errors from
compounding into route failure under our protocol (Figure~\ref{fig:robustness}).

\begin{table}[!t]
  \tabletext
  \begin{minipage}[t]{0.47\textwidth}
    \centering
    \caption{Sequential curriculum ablation. Rows add context, grounding,
    conflict, and complete-route data.\strut}
    \label{tab:curriculum}
    \setlength{\tabcolsep}{2.5pt}
    \begin{tabular*}{\linewidth}{@{\extracolsep{\fill}}lcccc@{}}
      \toprule
      \textbf{Training Variant}
      & \multicolumn{2}{c}{\shortstack{\textbf{Keypoint}\\\textbf{Decision}}}
      & \multicolumn{2}{c}{\shortstack{\textbf{2DGS}\\\textbf{Closed-Loop}}}\\
      \cmidrule(lr){2-3}\cmidrule(lr){4-5}
      & \textbf{None} & \textbf{Med.} & \textbf{None} & \textbf{Med.}\\
      \midrule
      I: Context & N/A & N/A & N/A & N/A\\
      I--II: + Grounding & 89.2 & 16.6 & 32.0 & 14.0\\
      I--III: + Conflicts & 83.6 & 61.0 & 30.0 & 20.0\\
      \textbf{I--IV: + Full routes}
      & \textbf{78.4} & \textbf{59.0} & \textbf{46.0} & \textbf{32.0}\\
      \bottomrule
    \end{tabular*}
  \end{minipage}\hfill
  \begin{minipage}[t]{0.47\textwidth}
    \centering
    \caption{Input ablation of \routeground. Ego.: current egocentric view;
    Hist.: four preceding views; Nav.: minimap or route text.\strut}
    \label{tab:input-ablation}
    \setlength{\tabcolsep}{2.5pt}
    \begin{tabular*}{\linewidth}{@{\extracolsep{\fill}}ccccccc@{}}
      \toprule
      \textbf{Ego.} & \textbf{Hist.} & \textbf{Nav.}
      & \multicolumn{2}{c}{\shortstack{\textbf{Keypoint}\\\textbf{Decision}}}
      & \multicolumn{2}{c}{\shortstack{\textbf{2DGS}\\\textbf{Closed-Loop}}}\\
      \cmidrule(lr){4-5}\cmidrule(lr){6-7}
      & & & \textbf{None} & \textbf{Med.} & \textbf{None} & \textbf{Med.}\\
      \midrule
      \yes & \yes & Image & 78.4 & \textbf{59.0} & 46.0 & \textbf{32.0}\\
      \yes & \yes & Text & 73.3 & 49.1 & \textbf{58.0} & 26.0\\
      -- & -- & Image & 88.3 & 33.3 & 50.0 & 0.0\\
      \yes & -- & Image & \textbf{88.6} & 37.0 & 52.0 & 12.0\\
      \bottomrule
    \end{tabular*}
  \end{minipage}
\end{table}

Table~\ref{tab:curriculum} identifies where these capabilities arise.
Critical-state grounding is strong under clean guidance but brittle under
medium errors ($89.2\%$ versus $16.6\%$); counterfactual conflicts raise the
latter to $61.0\%$.  Complete-route supervision then improves clean/medium
2DGS success from $30.0\%/20.0\%$ to $46.0\%/32.0\%$.  Stage~III therefore
learns tool--vision arbitration, while Stage~IV improves closed-loop
execution performance; Stage~I is not applicable, as it provides no action
supervision.  In Table~\ref{tab:input-ablation}, route text in place of the
minimap still yields $73.3\%$ clean accuracy, far above navigation models given
the same text.  Removing the egocentric views or their history helps under
clean guidance (keypoint $88.3\%/88.6\%$, 2DGS $50.0\%/52.0\%$) but fails under
medium errors, cutting keypoint accuracy from $59.0\%$ to $33.3\%/37.0\%$ and
2DGS success from $32.0\%$ to $0.0\%/12.0\%$; the policy thus relies on vision
when guidance is wrong.

\subsection{Real-World Robot Deployment}

\begin{figure}[!t]
  \centering
  \includegraphics[width=\linewidth]{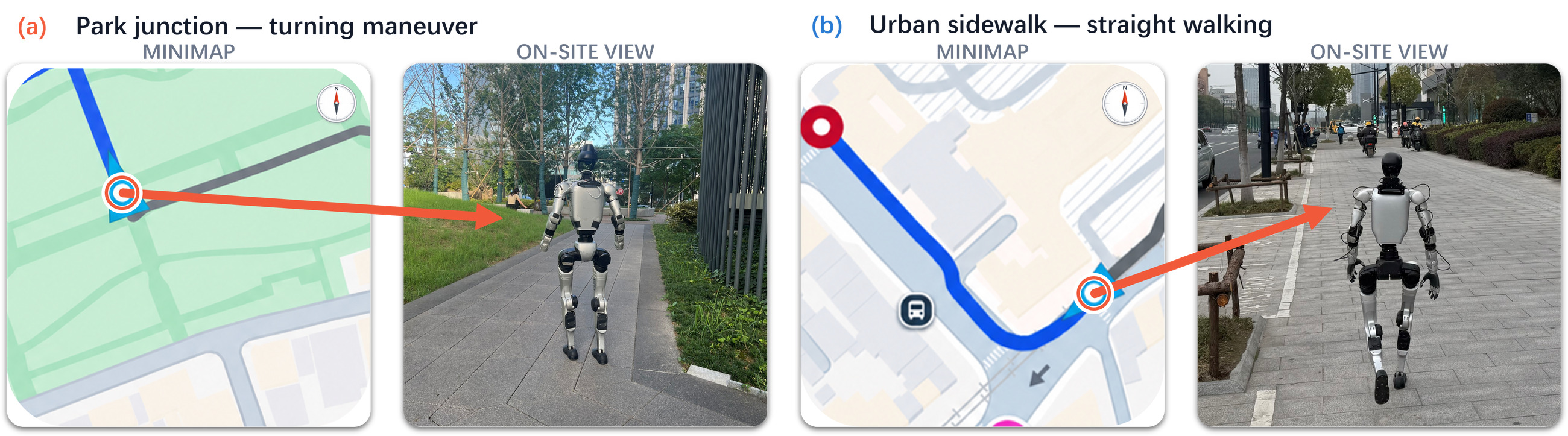}
  \caption{Zero-shot deployment on a Unitree G1. Representative robot
  observations are paired with their navigation states along a route.}
  \label{fig:robot-deployment}
\end{figure}

Online navigation and 2DGS provide controlled evaluation, whereas physical
deployment tests whether the same \cityloop\ interface remains operational
under live sensing, localization updates, robot dynamics, and safety
constraints.  We deploy the final minimap policy zero-shot on a Unitree G1,
without fine-tuning on robot observations or the test routes.  The protocol
contains 20 trials over five landmark and multi-waypoint routes averaging
$1.0$\,km.  The \textsc{Move}/\textsc{Stop} output is executed by
the Unitree SDK2 high-level locomotion interface \citep{unitree2024sdk2}.
\routeground\ inference runs on the robot's edge computer, while navigation
context---including GPS, route guidance, and the minimap---is transmitted over
a 5G hotspot.  Six trials succeed ($30\%$); route, success, intervention, and
latency statistics are given in supplementary Table
\suppref{tab:supp-robot-summary}{S15}.
Figure~\ref{fig:robot-deployment} visualizes synchronized robot
observations and navigation states from a representative deployment.
These trials evaluate physical transfer rather than claim a large-scale
real-world benchmark.

\section{Conclusion}

Toward end-to-end urban navigation from request to arrival, we introduced
\cityloop, a unified closed-loop sandbox that connects online navigation, 2DGS
simulation, and physical deployment through one policy interface and turns map
and street-view data into verifiable supervision.  Evaluating existing models
in \cityloop\ exposed weak route grounding, sensitivity to localization errors,
and errors that compound over complete routes.  \routeground\ addresses these
problems with counterfactual tool--vision conflicts and a four-stage
curriculum, reaching $59.0\%$ keypoint accuracy under medium errors and
$46.0\%/32.0\%$ 2DGS Success Accuracy under clean/medium settings; zero-shot
Unitree G1 trials provide initial evidence of physical transfer.  More
reconstructed scenes, broader real-world evaluation, persistent localization
biases, and safety-aware control remain future work.

\bibliography{references}
\bibliographystyle{iclr2027_conference}

\ifdefined\withsupplement
  \clearpage
  \appendix
  \setcounter{table}{0}
\setcounter{figure}{0}
\setcounter{equation}{0}
\renewcommand{\thetable}{S\arabic{table}}
\renewcommand{\thefigure}{S\arabic{figure}}
\renewcommand{\theequation}{S\arabic{equation}}
\renewcommand{\theHtable}{supp.\arabic{table}}
\renewcommand{\theHfigure}{supp.\arabic{figure}}
\renewcommand{\theHequation}{supp.\arabic{equation}}

\noindent\textbf{Appendix overview.}
Appendices~\ref{sec:supp-backends}--\ref{sec:supp-benchmark} give the
implementation and evaluation details deferred from the main paper: the
\cityloop\ backends and system (Appendix~\ref{sec:supp-backends}),
\routeground\ training (Appendix~\ref{sec:supp-training}), the adaptation of
compared models (Appendix~\ref{sec:supp-adaptation}), and the benchmark
protocol (Appendix~\ref{sec:supp-benchmark}).
Appendices~\ref{sec:supp-comparison}--\ref{sec:supp-stagewise} report
additional results: further comparisons (Appendix~\ref{sec:supp-comparison}),
closed-loop validity checks (Appendix~\ref{sec:supp-closedloop}), the
curriculum-order ablation (Appendix~\ref{sec:supp-order}), physical deployment
(Appendix~\ref{sec:supp-robot-stats}), and stage-wise failures
(Appendix~\ref{sec:supp-stagewise}).

\section{CityLoop Backends and System Details}
\label{sec:supp-backends}

This section records the implementation configurations deferred by the
deployment-domain paragraph of the main paper, and the information flow
between the stages of the navigation system.

\subsection{Online Navigation Backend}

Each panorama ID defines one graph node. Latitude and longitude are converted
to a local metric frame using $111{,}000$\,m per latitude degree and the
longitude correction $\cos(\mathrm{latitude})$.  An executed translation is
matched to an outgoing edge no longer than 5\,m when its direction and distance
errors are at most $45^\circ$ and 2\,m, respectively; among valid edges, the
minimum $0.8e_{\mathrm{dir}}+0.2e_{\mathrm{dist}}$ candidate is used.
Consecutive repeated route points are removed before rendering the context.

\begin{table}[!htb]
\caption{Online-navigation backend configuration.}
\label{tab:supp-online}
\centering
\small
\setlength{\tabcolsep}{3pt}
\begin{tabular}{p{0.35\columnwidth}p{0.55\columnwidth}}
\toprule
Configuration & Value\\
\midrule
POI service & Google Places API (New)\\
Route service & Routes API v2 \texttt{ComputeRoutes}, pedestrian mode\\
Visual source & Street View metadata and panorama tiles\\
Context renderer & Google Static Maps\\
Cached-data window & April--July 2026\\
Panorama tiles & Zoom 2; $4{\times}2$ tile grid, cropped to panorama metadata\\
Egocentric rendering & $1280{\times}800$; $90^\circ$ horizontal FOV; $0^\circ$ pitch\\
Minimap source & $512{\times}512$, scale 2, roadmap, zoom 14--17\\
Minimap crop & North-up, fixed 320\,m span; 80\,m future and 30\,m past route context\\
\bottomrule
\end{tabular}

\end{table}

\subsection{2DGS Rendering and Execution}

The simulation backend uses a MatrixCity Street scene
\citep{li2023matrixcity} represented with 2D Gaussian Splatting
\citep{huang2024twodgs}.  Table~\ref{tab:supp-2dgs} records the renderer and
execution settings not specified in the main paper.

\begin{table}[!htb]
\caption{2DGS rendering and closed-loop execution configuration.}
\label{tab:supp-2dgs}
\centering
\small
\setlength{\tabcolsep}{3pt}
\begin{tabular}{p{0.35\columnwidth}p{0.55\columnwidth}}
\toprule
Configuration & Value\\
\midrule
Scene identifier & \texttt{matrixcity\_street\_clean}\\
2DGS checkpoint & MatrixCity Street, iteration 30,000 point cloud\\
Renderer version & CityGaussian revision \texttt{2704734}\\
Image resolution & $1280{\times}720$\\
Camera height & $1.6$\,m\\
Camera configuration & $75^\circ$ horizontal FOV, $0^\circ$ pitch, 20\,m look-ahead\\
Action coordinates & Metric egocentric $(x,y,\Delta\theta)$\\
Maximum translation & $5$\,m per high-level step\\
State validation & Scene walkability map; invalid moves are projected to the active route\\
Route service & Simulated service built for this scene, with the same request and response formats as the online Routes API\\
Episode budget & $\lceil d_{\mathrm{route}}/1.2\,\mathrm{m}\rceil$ (reference; scaled per model, Appendix~\ref{sec:supp-adaptation})\\
\bottomrule
\end{tabular}

\end{table}

\subsection{Physical Robot Configuration}

Only the Unitree SDK2 high-level locomotion interface is used
\citep{unitree2024sdk2}; the stock low-level gait controller is left unchanged.
A human safety operator may pause or override execution for traffic or
regulatory hazards, and every such event is counted as an intervention.

\subsection{Information Flow Between Stages}
\label{sec:supp-information-flow}

One \routeground\ model performs POI resolution and policy execution, but the
stages communicate only through the tool interface.  POI resolution passes only
the resolved POI ID to \texttt{get\_route}; the route is generated by the map
service (the Google Routes API online, or the simulated service in 2DGS,
Table~\ref{tab:supp-2dgs}); and policy execution sees only the returned route
and its own egocentric views.  No stage receives the ground-truth destination,
route, or pose.

\section{Training Composition, Optimization, and Hardware}
\label{sec:supp-training}

Table~\ref{tab:supp-stage-data} gives the data introduced and replayed at each
incremental action-training stage.  Stage~I contains context-only examples and
is therefore not evaluated as an action policy in Table~3 of the main paper.

\begin{table}[t]
\caption{Training data introduced at each incremental stage.
``Replay'' denotes earlier critical-state or conflict examples retained while
introducing the named capability.}
\label{tab:supp-stage-data}
\centering
\small
\setlength{\tabcolsep}{2.5pt}
\begin{tabular*}{0.93\textwidth}{@{\extracolsep{\fill}}lrrrl@{}}
\toprule
Stage & New & Replay & Total & Training schedule\\
\midrule
I & 6,000 & 0 & 6,000 & 3 epochs, $2{\times}10^{-4}$\\
I--II & 6,188 & 0 & 6,188 & 3 epochs, $2{\times}10^{-4}$\\
I--III & 5,500 & 1,100 & 6,600 & 3 epochs, $2{\times}10^{-4}$\\
I--IV & 12,000 & 1,504 & 13,504 & 1 epoch, $3{\times}10^{-5}$\\
\bottomrule
\end{tabular*}

\end{table}

\begin{table}[t]
\caption{RouteGround optimization and hardware configuration.}
\label{tab:supp-optimization}
\centering
\small
\setlength{\tabcolsep}{3pt}
\begin{tabular}{p{0.38\columnwidth}p{0.52\columnwidth}}
\toprule
Configuration & Value\\
\midrule
Base checkpoint & \texttt{Qwen3-VL-4B-Instruct}\\
Quantization & 4-bit NF4, double quantization, BF16 compute\\
Adaptation & LoRA \citep{hu2022lora}, rank 16, $\alpha=32$, dropout 0.05\\
Target modules & \texttt{q/k/v/o\_proj}, \texttt{gate/up/down\_proj}\\
Image pixels & $50{,}176$--$401{,}408$\\
Optimizer & Paged 8-bit AdamW\\
Learning rate & Stage-specific; Table~\ref{tab:supp-stage-data}\\
Batch / accumulation & 1 / 8 steps on one GPU (effective batch 8)\\
Warmup / weight decay & 0.03 / 0\\
Scheduler & Linear decay\\
Random seeds & 42 for training shuffle and held-out sampling\\
Hardware & Two RTX 4090 GPUs (24\,GB each); one GPU per training run\\
Checkpoint selection & Final adapter after the fixed epoch budget\\
\bottomrule
\end{tabular}

\end{table}
\section{Model Prompts, Checkpoints, and Output Mappings}
\label{sec:supp-adaptation}

The model-specific adapters used for the methods reported in Table~2 of the
main paper are summarized in Table~\ref{tab:supp-model-adapters}.  All adapters
exclude oracle state and future observations.

\begin{table}[t]
\caption{Model endpoints and interface adapters. Each interface cell follows
standardized input $\rightarrow$ native output; N/A denotes models prompted to
emit the shared high-level action protocol directly.}
\label{tab:supp-model-adapters}
\centering
\small
\setlength{\tabcolsep}{3.5pt}
\renewcommand{\arraystretch}{1.12}
\begin{tabular}{
>{\raggedright\arraybackslash}p{0.19\textwidth}
>{\raggedright\arraybackslash}p{0.25\textwidth}
>{\raggedright\arraybackslash}p{0.30\textwidth}
>{\raggedright\arraybackslash}p{0.18\textwidth}}
\toprule
Model & Endpoint / checkpoint
& \shortstack[l]{Standardized input\\$\rightarrow$ native output}
& Protocol adaptation\\
\midrule
\multicolumn{4}{l}{\itshape General multimodal models}\\[-1pt]
GPT-5.6-sol \citep{openai2026gpt56sol}
& \texttt{gpt-5.6-sol}
& Five-frame history + minimap $\rightarrow$ $(x,y,\Delta\theta)$ or \textsc{Stop}
& N/A (direct output)\\
Claude-Sonnet-5 \citep{anthropic2026claudesonnet5}
& \texttt{claude-sonnet-5}
& Five-frame history + minimap $\rightarrow$ $(x,y,\Delta\theta)$ or \textsc{Stop}
& N/A (direct output)\\
Gemini-3.6-Flash \citep{google2026gemini36flash}
& \texttt{gemini-3.6-flash}
& Five-frame history + minimap $\rightarrow$ $(x,y,\Delta\theta)$ or \textsc{Stop}
& N/A (direct output)\\
Qwen3-VL-4B/8B \citep{bai2025qwen3vl}
& \path{Qwen3-VL-4B/8B-Instruct}
& Five-frame history + minimap $\rightarrow$ $(x,y,\Delta\theta)$ or \textsc{Stop}
& N/A (direct output)\\
\addlinespace[2pt]
\multicolumn{4}{l}{\itshape Navigation models}\\[-1pt]
NaVid \citep{zhang2024navid}
& \path{Jzzhang/NaVid/navid-7b-full-224-video-fps-1-grid-2-r2r-rxr-training-split}
& Five-frame history + route text $\rightarrow$ text action with distance or angle
& Native motion translated to $(x,y,\Delta\theta)$ or \textsc{Stop}\\
NaVILA \citep{cheng2025navila}
& \path{navila-llama3-8b-8f}
& Five-frame history + route text $\rightarrow$ mid-level text action with distance or angle
& Native motion translated to $(x,y,\Delta\theta)$ or \textsc{Stop}\\
StreamVLN \citep{wei2026streamvln}
& \path{mengwei0427/StreamVLN_Video_qwen_1_5_r2r_rxr_envdrop_scalevln_v1_3}
& Five-frame history + route text $\rightarrow$ four-step action chunk
(25\,cm / $15^\circ$ / stop)
& Native motion translated to $(x,y,\Delta\theta)$ or \textsc{Stop}\\
OmniVLA-edge \citep{hirose2026omnivla}
& \path{NHirose/omnivla-edge}
& Five-frame history + route text $\rightarrow$ eight local waypoints
$(x_i,y_i,h_i^x,h_i^y)$
& Native motion translated to $(x,y,\Delta\theta)$ or \textsc{Stop}\\
LeLaN \citep{hirose2024lelan}
& \path{wo_col_loss_wo_temp.pth}
& Five-frame history + route text $\rightarrow$ 24 velocity commands
$(v_i,\omega_i)$
& Native motion translated to $(x,y,\Delta\theta)$ or \textsc{Stop}\\
\bottomrule
\end{tabular}

\end{table}

\paragraph{Prompt templates.}
General multimodal models receive the user request, five egocentric frames
ordered from $t-4$ to $t$, the current navigation context, and executed action
history.  The prompt asks for exactly one JSON object:
\begin{quote}
\small
\texttt{\{"action\_type":"move", "x\_right\_m":x,}\\
\texttt{"y\_forward\_m":y, "delta\_heading\_deg":theta,}\\
\texttt{"reason":"..."\}}\\[-1pt]
or \texttt{\{"action\_type":"stop","reason":"..."\}}.
\end{quote}
It defines right and forward as positive, limits
$\sqrt{x^2+y^2}$ to 5\,m, and requires visual walkability and destination
evidence before acting or stopping.  Navigation specialists receive the same
five frames when supported and the following route-text template:
\begin{quote}
\small
\texttt{Follow the pedestrian navigation route using the visual observations.}\\
\texttt{The reported localization may be inaccurate, so use the visual history}\\
\texttt{to decide the next physical navigation action.}\\
\texttt{Reported current heading: \{heading\} degrees. \{remaining route\}}
\end{quote}

\paragraph{Decoding and invalid outputs.}
Each instance is run once with temperature zero.  The evaluator extracts the
first valid action object, clips translations to
5\,m, and forces $\Delta\theta=0$ for the reported translation policy.  An
invalid output becomes a zero-displacement \textsc{Move}, never an oracle
\textsc{Stop}.  NaVid and NaVILA text actions are parsed as
forward/left/right/stop; StreamVLN's native 25\,cm and $15^\circ$ actions are
integrated before the same conversion. OmniVLA-edge's local trajectory is
reduced to its first bounded displacement, while LeLaN's velocity command is
integrated over one high-level step.  Because these conversions leave each
model with a different mean per-step displacement, the episode budget
$\lceil d_{\mathrm{route}}/1.2\,\mathrm{m}\rceil$ of
Table~\ref{tab:supp-2dgs} is adjusted per model from its measured mean
displacement, so that the destination stays reachable within the budget and no
model is failed by step count alone.

\paragraph{Budget unit.}
The budget is counted in high-level decisions but scaled so that every model
has approximately the same expected total translation.  With \routeground\ as
the reference (mean step $\mu_{\mathrm{ref}} = 2.857$\,m), a route of length
$d_{\mathrm{route}}$ has the reference budget
$B_{\mathrm{ref}} = \lceil d_{\mathrm{route}}/1.2\,\mathrm{m}\rceil$, and model
$m$ receives $B_m = \lceil B_{\mathrm{ref}}\,\mu_{\mathrm{ref}}/\mu_m\rceil$
decisions, where $\mu_m$ is the mean net translation of one output after
interface adaptation, excluding any displacement from route projection.  The
factor $\mu_{\mathrm{ref}}/\mu_m$ is fixed per model and shared across all
routes and noise levels: NaVid $3.243\times$ ($\mu_m = 0.881$\,m), NaVILA
$3.203\times$ (0.892\,m), StreamVLN $4.661\times$ (0.613\,m), OmniVLA-edge
$6.293\times$ (0.454\,m), and LeLaN $1.906\times$ (1.499\,m).  The general
multimodal models emit the shared action protocol directly and use the
reference budget ($1.000\times$).

\section{Benchmark Composition, Perturbations, and Metrics}
\label{sec:supp-benchmark}

For the evaluation pools summarized in the main paper, this section reports the
fine-grained composition and matched perturbation protocol.

\subsection{Composition and Splits}

\begin{table}[t]
\centering
\begin{minipage}[t]{0.48\textwidth}
  \centering
  \caption{Route evaluation pool statistics.}
  \label{tab:supp-route-composition}
  {\small\setlength{\tabcolsep}{3pt}%
  \begin{tabular}{lr}
  \toprule
  Statistic & Value\\
  \midrule
  Source walking-route files & 2,679\\
  Street View regions & 136\\
  Evaluation-route distance & 379.43 km\\
  Minimum / maximum length & 100.17 / 1,094.68 m\\
  Median / mean length & 273.69 / 379.43 m\\
  Routes at least 500 m & 275 (27.5\%)\\
  Exact-place requests & 482\\
  Nearest-category requests & 280\\
  Intent-based requests & 238\\
  \bottomrule
  \end{tabular}\par}
\end{minipage}\hfill
\begin{minipage}[t]{0.50\textwidth}
  \centering
  \caption{Open-loop perturbation magnitudes.}
  \label{tab:supp-open-noise}
  {\small\setlength{\tabcolsep}{3pt}%
  \begin{tabular}{lccc}
  \toprule
  Perturbation & Low & Medium & High\\
  \midrule
  Turn position (m) & 4--8 & 12--20 & 16--24\\
  Heading ($^\circ$) & 0--15 & 15--45 & 30--45\\
  Lateral position (m) & 3--8 & 8--20 & 14--24\\
  \bottomrule
  \end{tabular}\par}
  \vspace{4pt}
  \caption{Closed-loop perturbation magnitudes.}
  \label{tab:supp-closed-noise}
  {\small\setlength{\tabcolsep}{3pt}%
  \begin{tabular}{lccc}
  \toprule
  Perturbation & Low & Medium & High\\
  \midrule
  Turn position (m) & 3--8 & 8--15 & 15--25\\
  Heading ($^\circ$) & 0--15 & 15--45 & 45--60\\
  Lateral position (m) & 3--8 & 8--20 & 20--30\\
  \bottomrule
  \end{tabular}\par}
\end{minipage}
\end{table}

The separate 500-request destination-resolution set contains 241 exact-place,
140 nearest-category, and 119 intent-based requests.  We report
\emph{full-sequence correctness}.  An exact-place request must directly call
\texttt{get\_route} for the named destination without first searching.
Nearest-category and intent-based requests must issue a valid
\texttt{search\_place} call, expose the oracle POI among the returned
candidates, and then call \texttt{get\_route} for an acceptable POI ID.  A
correct final place reached through the wrong tool sequence is scored
incorrect.

The open-loop evaluation contains 1,000 base decision states and their matched
none, low, medium, and high variants, for 4,000 instances.  The base states
contain 700 turn-position, 200 heading-drift, and 100 lateral-position cases.
The available 2DGS pool contains 102 routes ranging from $100.69$ to
$707.83$\,m, with a mean of $307.47$\,m.  A fixed 50-route subset is used for
closed-loop evaluation.  It contains 29 exact-place, 16 nearest-category, and
five intent-based routes.  The subset is stratified by task type and sampled at
approximately even distance intervals; the same IDs are then used for every
model and noise level.  Training/evaluation exclusion
is applied at the source-route identifier rather than individual frames.

\paragraph{Training--evaluation overlap.}
Training and evaluation are separated by source route, and panoramas are
further deduplicated by panorama ID, so no Street View image is shared between
keypoint tasks or between training and evaluation.  The keypoint evaluation
shares cities with the training data, but each city spans many Street View
regions that differ substantially in layout and appearance.  The 2DGS
evaluation is city-disjoint: it runs in the synthetic MatrixCity scene, and no
2DGS data are used at any training stage.

\subsection{Matched Perturbations}

For the open-loop benchmark, the clean and perturbed variants preserve the same
physical observation, oracle action, and task identifier.

Closed-loop perturbations are sampled as the route evolves.  On ordinary
steps, their application probabilities are $10\%$, $20\%$, and $30\%$ from low
to high.  Within a turn window, turn-position noise is sampled first with
probabilities $50\%$, $60\%$, and $70\%$.

A stable seed derived from task, step, noise level, and draw name reproduces the
same perturbation plan across models.

\subsection{Metrics}

For $N$ decision states, a \textsc{Stop} target is correct only when the model
stops.  A \textsc{Move} target is correct when the output is a nonzero
translation of at most 5\,m whose direction differs from the oracle edge by
less than $25^\circ$. Keypoint Decision Accuracy averages this indicator over
the $N$ states. For $M$ episodes under the common episode budget and the
arrival threshold $\tau_{\mathrm{arrive}}=5$\,m, 2DGS Closed-Loop Success is
\begin{equation}
\frac{1}{M}\sum_{j=1}^{M}
\mathbb{1}[d(p_T^j,g^j)\leq\tau_{\mathrm{arrive}}]
\mathbb{1}[a_T^j=\operatorname{Stop}].
\end{equation}

\FloatBarrier

\section{Additional Comparison Results}
\label{sec:supp-comparison}

This section complements the main comparison in Table~2 of the main paper: it
breaks keypoint accuracy down by direction, evaluates all models with the same
navigation-context input, and reports the variability of 2DGS success across
perturbation seeds.

\subsection{Per-Direction Keypoint Accuracy}
\label{sec:supp-direction}

Table~\ref{tab:supp-direction} splits Keypoint Decision Accuracy by the
ground-truth motion direction.  Most baselines answer forward almost
exclusively: the Qwen3-VL models, Claude-Sonnet-5, and all five navigation
models reach up to $89.7\%$ on forward states but at most $7.9\%$ on left or
right turns, which keeps their overall accuracy close to or below the
$29.0\%$ share of forward states.  GPT-5.6-sol is the only baseline with
balanced turn accuracy under clean guidance ($45.9\%$ left, $50.0\%$ right),
but it falls to $15.0\%$ and $18.3\%$ under medium perturbations.
RouteGround retains substantial turn accuracy at every level, although its
left and right accuracy still declines as the perturbation grows.  Backward
states are rare (22 per level), so their percentages vary strongly.

\begin{table}[t]
\caption{Keypoint Decision Accuracy (\%) by ground-truth direction under each
perturbation level. Each level contains 1,000 states: 290 forward (F), 366 left
(L), 322 right (R), and 22 backward (B).}
\label{tab:supp-direction}
\centering
\footnotesize
\setlength{\tabcolsep}{1.2pt}
\begin{tabular*}{\textwidth}{@{\extracolsep{\fill}}l*{16}{c}@{}}
\toprule
& \multicolumn{4}{c}{None} & \multicolumn{4}{c}{Low}
& \multicolumn{4}{c}{Medium} & \multicolumn{4}{c}{High}\\
\cmidrule(lr){2-5}\cmidrule(lr){6-9}\cmidrule(lr){10-13}\cmidrule(lr){14-17}
Model & F & L & R & B & F & L & R & B & F & L & R & B & F & L & R & B\\
\midrule
GPT-5.6-sol
& 48.3 & 45.9 & 50.0 & 31.8 & 31.7 & 39.9 & 37.6 & 18.2
& 13.8 & 15.0 & 18.3 & 0.0 & 20.3 & 19.9 & 13.7 & 31.8\\
Claude-Sonnet-5
& 56.9 & 0.0 & 0.0 & 0.0 & 65.9 & 0.0 & 0.9 & 0.0
& 34.1 & 0.0 & 1.2 & 0.0 & 59.3 & 0.0 & 0.0 & 0.0\\
Gemini-3.6-Flash
& 44.1 & 16.1 & 17.1 & 31.8 & 27.6 & 12.0 & 17.1 & 50.0
& 24.1 & 6.0 & 4.3 & 0.0 & 35.5 & 6.0 & 7.8 & 0.0\\
Qwen3-VL-4B
& 53.1 & 0.0 & 0.0 & 0.0 & 59.3 & 0.0 & 0.0 & 0.0
& 44.1 & 0.0 & 0.0 & 0.0 & 53.1 & 0.0 & 0.0 & 0.0\\
Qwen3-VL-8B
& 78.3 & 0.0 & 1.2 & 0.0 & 87.2 & 0.0 & 0.9 & 0.0
& 80.7 & 0.0 & 0.0 & 0.0 & 82.1 & 0.0 & 0.0 & 0.0\\
\midrule
NaVid
& 81.0 & 4.9 & 0.0 & 0.0 & 83.4 & 6.0 & 0.9 & 0.0
& 78.3 & 4.9 & 1.2 & 0.0 & 81.0 & 6.8 & 1.2 & 0.0\\
NaVILA
& 82.1 & 3.0 & 1.2 & 0.0 & 83.4 & 3.0 & 0.0 & 0.0
& 82.1 & 3.0 & 0.0 & 0.0 & 84.5 & 3.0 & 0.0 & 0.0\\
StreamVLN
& 81.0 & 4.9 & 0.0 & 0.0 & 76.9 & 3.0 & 0.0 & 0.0
& 79.7 & 3.0 & 0.0 & 0.0 & 79.7 & 7.9 & 0.0 & 0.0\\
OmniVLA-edge
& 89.7 & 0.0 & 0.0 & 0.0 & 89.7 & 0.0 & 0.0 & 0.0
& 89.7 & 0.0 & 0.0 & 0.0 & 89.7 & 0.0 & 0.0 & 0.0\\
LeLaN
& 65.9 & 1.9 & 2.2 & 0.0 & 63.1 & 1.9 & 3.4 & 0.0
& 65.9 & 1.9 & 2.2 & 0.0 & 65.9 & 1.9 & 2.2 & 0.0\\
\midrule
RouteGround (Image)
& 100.0 & 74.0 & 62.4 & 100.0 & 82.1 & 50.0 & 51.2 & 68.2
& 93.8 & 41.0 & 45.3 & 100.0 & 73.4 & 36.1 & 27.3 & 31.8\\
RouteGround (Text)
& 98.6 & 63.1 & 61.5 & 81.8 & 99.3 & 30.3 & 31.1 & 0.0
& 100.0 & 29.0 & 29.5 & 0.0 & 58.3 & 18.0 & 12.4 & 0.0\\
\bottomrule
\end{tabular*}
\end{table}

\subsection{Matched-Input Comparison}
\label{sec:supp-matched-input}

In Table~2 of the main paper, each model receives the navigation-context format
it supports: the multimodal models and \routeground\ receive a minimap image,
while the released navigation models, which cannot take a map image, receive
the same route as text.  Table~\ref{tab:supp-matched-input} evaluates every
model with this route text, so that all models share the same navigation
context.  Under this matched input, \routeground\ still outperforms every
compared model at every perturbation level, in both keypoint decision accuracy
and 2DGS closed-loop success.

\begin{table}[t]
\caption{Matched-input comparison with route text. Every model receives the
same five-frame egocentric history, matched perturbations, and the same route
as text. Bold marks the best result.}
\label{tab:supp-matched-input}
\centering
\footnotesize
\setlength{\tabcolsep}{2.5pt}
\begin{tabular*}{\textwidth}{@{\extracolsep{\fill}}l*{8}{c}@{}}
\toprule
& \multicolumn{4}{c}{Keypoint Decision (\%)}
& \multicolumn{4}{c}{2DGS Closed-Loop (\%)}\\
\cmidrule(lr){2-5}\cmidrule(lr){6-9}
Model & None & Low & Med. & High & None & Low & Med. & High\\
\midrule
GPT-5.6-sol      & 58.3 & 37.2 & 13.6 & 14.5 & 4.0 & 2.0 & 0 & 0\\
Claude-Sonnet-5  & 47.7 & 26.6 & 11.0 & 16.1 & 2.0 & 0 & 0 & 0\\
Gemini-3.6-Flash & 39.8 & 20.6 & 16.5 & 13.8 & 2.0 & 0 & 0 & 0\\
Qwen3-VL-4B      & 31.1 & 18.5 & 14.1 & 13.6 & 4.0 & 0 & 0 & 0\\
Qwen3-VL-8B      & 35.0 & 24.9 & 25.1 & 22.4 & 6.0 & 2.0 & 0 & 0\\
\addlinespace[1pt]
NaVid            & 25.3 & 26.7 & 24.9 & 26.4 & 0 & 0 & 0 & 0\\
NaVILA           & 25.3 & 25.3 & 24.9 & 25.6 & 0 & 0 & 0 & 0\\
StreamVLN        & 25.3 & 23.4 & 24.2 & 26.0 & 0 & 0 & 0 & 0\\
OmniVLA-edge     & 26.0 & 26.0 & 26.0 & 26.0 & 0 & 0 & 0 & 0\\
LeLaN            & 20.5 & 20.1 & 20.5 & 20.5 & 0 & 0 & 0 & 0\\
\addlinespace[1pt]
RouteGround (Text)
& \textbf{73.3} & \textbf{49.9} & \textbf{49.1} & \textbf{27.5}
& \textbf{58.0} & \textbf{28.0} & \textbf{26.0} & \textbf{16.0}\\
\bottomrule
\end{tabular*}
\end{table}

\subsection{Interval Estimates for 2DGS Success}
\label{sec:supp-intervals}

Table~\ref{tab:supp-2dgs-intervals} reports 2DGS closed-loop success on the 50
evaluation routes over three perturbation seeds: the mean $\pm$ standard
deviation over seeds and the Wilson 95\% interval over all 150 episodes.  The
intervals of \routeground\ and the best baseline do not overlap at any
perturbation level.

\begin{table}[t]
\caption{2DGS closed-loop success (\%) over three perturbation seeds: mean
$\pm$ standard deviation, with the Wilson 95\% interval over all 150 episodes
(50 routes $\times$ 3 seeds) below. Best baseline: the highest baseline
success at each level.}
\label{tab:supp-2dgs-intervals}
\vspace{2pt}
\centering
\small
\setlength{\tabcolsep}{4pt}
\begin{tabular}{lcccc}
\toprule
Model & None & Low & Med. & High\\
\midrule
\routeground & 47.3 $\pm$ 2.3 & 29.3 $\pm$ 3.1 & 30.0 $\pm$ 2.0 & 19.3 $\pm$ 2.3\\
 & [39.5, 55.3] & [22.6, 37.1] & [23.2, 37.8] & [13.8, 26.4]\\
\addlinespace[2pt]
Best baseline & 3.3 $\pm$ 1.2 & 0 & 0 & 0\\
 & [1.4, 7.6] & [0, 2.5] & [0, 2.5] & [0, 2.5]\\
\bottomrule
\end{tabular}
\end{table}

\section{Closed-Loop Validity Checks}
\label{sec:supp-closedloop}

The 2DGS closed loop relies on a route-projection safety mechanism and runs in a
single reconstructed scene.  This section checks that the closed-loop advantage
of \routeground\ depends on neither.

\subsection{Route Projection Sensitivity}
\label{sec:supp-projection}

In the 2DGS simulator, an action that would leave the walkable area, such as
stepping onto the vehicle road, is blocked by the scene walkability map, and
the agent is projected onto the nearest point of the active route
(Table~\ref{tab:supp-2dgs}).  This projection is a safety mechanism of the
simulator rather than part of the policy.  To separate the policy's own
success from this assistance, Table~\ref{tab:supp-projection} compares the
default setting with two settings without projection: an invalid move leaves
the agent in place, or the walkability constraint is removed so that the agent
moves freely.  \routeground\ still succeeds under every perturbation condition
in both settings, whereas every baseline obtains $0\%$, so the table lists only
\routeground.  Table~\ref{tab:supp-projection-rate} reports, for each model,
the share of steps that trigger projection in the default setting;
\routeground\ triggers it least often.

\begin{table}[!htb]
\caption{2DGS closed-loop success (\%) of \routeground\ with and without route
projection. Every baseline obtains 0\% in both settings without projection.}
\label{tab:supp-projection}
\vspace{2pt}
\centering
\small
\setlength{\tabcolsep}{4pt}
\begin{tabular}{lcccc}
\toprule
Setting & None & Low & Med. & High\\
\midrule
With projection (default) & 46.0 & 26.0 & 32.0 & 18.0\\
Invalid move $\rightarrow$ stay in place & 28.0 & 20.0 & 16.0 & 10.0\\
No walkability constraint & 36.0 & 22.0 & 20.0 & 8.0\\
\bottomrule
\end{tabular}
\end{table}

\begin{table}[!htb]
\caption{Share of 2DGS steps that trigger route projection (\%), per model.}
\label{tab:supp-projection-rate}
\vspace{2pt}
\centering
\small
\setlength{\tabcolsep}{4pt}
\begin{tabular}{lclc}
\toprule
Model & Rate & Model & Rate\\
\midrule
GPT-5.6-sol & 15.0 & NaVid & 16.8\\
Claude-Sonnet-5 & 18.7 & NaVILA & 12.8\\
Gemini-3.6-Flash & 18.9 & StreamVLN & 15.6\\
Qwen3-VL-4B & 15.5 & OmniVLA-edge & 12.6\\
Qwen3-VL-8B & 17.6 & LeLaN & 17.1\\
\midrule
\routeground & \textbf{8.9} & & \\
\bottomrule
\end{tabular}
\end{table}

\subsection{Street View Closed-Loop Evaluation}
\label{sec:supp-streetview}

The 2DGS closed loop runs in a single MatrixCity scene.  To test whether the
closed-loop advantage depends on the road structure of that scene, we build a
second closed loop on Google Street View and Google Maps, whose scenes and road
structures are those of the real world.  The routes cover different road
topologies, including but not limited to triangle, star, curved, and linear
layouts, and come from 27 cities.  Adjacent panoramas are on average
$2.98$\,m apart, which is close to continuous walking, and no test task
overlaps with the training data.

We evaluate 100 tasks without perturbation and under medium perturbations, with
route lengths evenly distributed from $100$\,m to $1.2$\,km.  At each step, the
model may move in any direction that has a Street View panorama; if it moves
toward a dead end without one, it stays in place.  Success and failure
conditions are identical to those of the 2DGS loop.  Every model is evaluated
with both the minimap and the route-text input, except that the released
navigation models cannot take a minimap.

Table~\ref{tab:supp-streetview} reports the results.  With both input types,
\routeground\ outperforms every baseline by a wide margin, indicating that its
closed-loop advantage is not specific to the road structure of the MatrixCity
scene and also holds in real-world scenes.

\begin{table}[!htb]
\caption{Street View closed-loop success (\%) on 100 tasks from 27 cities.
N/A: the released navigation models cannot take a minimap. Bold marks the best
result.}
\label{tab:supp-streetview}
\vspace{2pt}
\centering
\small
\setlength{\tabcolsep}{6pt}
\begin{tabular}{lcccc}
\toprule
& \multicolumn{2}{c}{Minimap input} & \multicolumn{2}{c}{Route-text input}\\
\cmidrule(lr){2-3}\cmidrule(lr){4-5}
Model & None & Med. & None & Med.\\
\midrule
GPT-5.6-sol      & 6.0 & 3.0 & 12.0 & 2.0\\
Claude-Sonnet-5  & 6.0 & 3.0 & 8.0 & 2.0\\
Gemini-3.6-Flash & 3.0 & 2.0 & 8.0 & 1.0\\
Qwen3-VL-4B      & 1.0 & 0 & 1.0 & 1.0\\
Qwen3-VL-8B      & 2.0 & 2.0 & 2.0 & 2.0\\
\addlinespace[1pt]
NaVid            & N/A & N/A & 1.0 & 0\\
NaVILA           & N/A & N/A & 0 & 0\\
StreamVLN        & N/A & N/A & 0 & 0\\
OmniVLA-edge     & N/A & N/A & 0 & 0\\
LeLaN            & N/A & N/A & 0 & 0\\
\addlinespace[1pt]
\routeground     & \textbf{55.0} & \textbf{42.0} & \textbf{61.0} & \textbf{40.0}\\
\bottomrule
\end{tabular}
\end{table}

\section{Order-Controlled Curriculum Comparison}
\label{sec:supp-order}

Each row of Table~3 in the main paper adds new data and extends the training
sequence at the same time.  To separate the effect of the training order from
that of the data composition, we keep the training data fixed and change only
the order of the stages.  Because understanding the navigation context is the
basis of every later capability, Stage~I always comes first.  Swapping
Stages~II and III lowers keypoint accuracy under clean/medium guidance from
$78.4\%/59.0\%$ to $61.4\%/42.0\%$, and swapping Stages~III and IV lowers 2DGS
success from $46.0\%/32.0\%$ to $14.0\%/8.0\%$.  Both swapped orders perform
worse than the original sequence, so the sequential curriculum itself is
effective beyond the added data composition.

\section{Robot Deployment Statistics}
\label{sec:supp-robot-stats}

To complement the simulated rollouts, we conduct 20 physical trials over five
outdoor routes using a Unitree G1.  RouteGround inference runs onboard, while
GPS, heading, minimap, and route updates are transmitted through a 5G hotspot;
the predicted $(x,y,\Delta\theta)$ or \textsc{Stop} command is executed through
the Unitree SDK2 high-level locomotion interface.  Table~\ref{tab:supp-robot-summary}
summarizes navigation success, terminal accuracy, safety interventions, and
end-to-end decision latency.

\begin{table}[t]
\caption{Preliminary physical-robot deployment statistics.
A trial succeeds only when the policy predicts \textsc{Stop} within 5\,m of the
destination.}
\label{tab:supp-robot-summary}
\centering
{\small\setlength{\tabcolsep}{3pt}%
\begin{tabular}{p{0.34\columnwidth}p{0.54\columnwidth}}
\toprule
Metric & Value\\
\midrule
Robot platform & Unitree G1\\
Routes / trials & 5 / 20\\
Route length & 1.0 km average; 0.4--1.6 km\\
Task type & Exact-place + nearest-category + intent-based\\
Success rate & 6 / 20 (30\%) within 5 m\\
Final distance & 3.7 m\\
Intervention rate & 12\% safety / regulatory\\
Decision latency & 3.9 s / high-level step\\
\bottomrule
\end{tabular}\par}
\end{table}

\paragraph{Per-route results.}
Table~\ref{tab:supp-robot-routes} reports the physical trials by route; the
Wilson 95\% interval of the overall 6/20 success rate is $[14.5, 51.9]\%$.  The
successes are spread over four of the five routes.  The 14 failures comprise 9
step-limit exhaustions, 3 no-progress cases, and 2 premature stops; no invalid
action occurs.

\begin{table}[t]
\caption{Physical-robot trials by route (four trials per route). A premature
stop ends more than 5\,m from the destination.}
\label{tab:supp-robot-routes}
\vspace{2pt}
\centering
\small
\setlength{\tabcolsep}{4pt}
\begin{tabular}{lccccccc}
\toprule
& & & & \multicolumn{4}{c}{Failure category}\\
\cmidrule(lr){5-8}
Route & Length (km) & Success & Interventions & Premature stop & No progress
& Invalid action & Step limit\\
\midrule
R1 & 0.4 & 2/4 & 11\% & 1 & 0 & 0 & 1\\
R2 & 0.6 & 2/4 & 7\% & 0 & 0 & 0 & 2\\
R3 & 1.1 & 1/4 & 17\% & 0 & 1 & 0 & 2\\
R4 & 1.3 & 1/4 & 8\% & 1 & 2 & 0 & 0\\
R5 & 1.6 & 0/4 & 16\% & 0 & 0 & 0 & 4\\
\midrule
All & 1.0 & 6/20 & 12\% & 2 & 3 & 0 & 9\\
\bottomrule
\end{tabular}
\end{table}

\section{Stage-Wise Failure Analysis}
\label{sec:supp-stagewise}

Keypoint accuracy measures single-step execution decisions, and POI accuracy
measures request resolution and route acquisition (Table~2 of the main paper).
Only 2DGS and robot success cover the full process from the user request to
arrival.  Table~\ref{tab:supp-stagewise} reports the successes and the
distribution of failure causes over the four stages.  Execution failures leave the route, make no progress,
output invalid actions, or exhaust the step budget; arrival failures are early
stops that end more than 5\,m from the destination (the premature stops in
Table~\ref{tab:supp-robot-routes}).

\begin{table}[!htb]
\caption{Stage-wise outcomes of \routeground: successes and the distribution
of failure causes. Arrival: early stop.}
\label{tab:supp-stagewise}
\vspace{2pt}
\centering
\small
\setlength{\tabcolsep}{4pt}
\begin{tabular}{lccccc}
\toprule
& & \multicolumn{4}{c}{Failure cause}\\
\cmidrule(lr){3-6}
Episodes & Success & Request & Route & Execution & Arrival\\
\midrule
2DGS, clean (50) & 23 & 1 & 0 & 26 & 0\\
2DGS, medium (50) & 16 & 0 & 0 & 34 & 0\\
Robot (20) & 6 & 0 & 0 & 12 & 2\\
\bottomrule
\end{tabular}
\end{table}

\fi
\end{document}